\documentclass[10pt,twocolumn,letterpaper]{article}

\usepackage[pagenumbers]{cvpr} % To force page numbers, e.g. for an arXiv version
\usepackage{tabularx}
\usepackage{placeins}
\newlength{\hparamvaluewidth}
\usepackage{xspace}
\newcommand{\method}{\textsc{Rearview}\xspace}
\definecolor{cvprblue}{rgb}{0.21,0.49,0.74}
\usepackage[pagebackref,breaklinks,colorlinks,allcolors=cvprblue]{hyperref}
\usepackage{capt-of}
\def\confName{CVPR}
\def\confYear{2027}

\title{\method: A Memory-Augmented World-Action Model with Key-Moment Lookahead for Humanoid Whole-Body Manipulation}
\author{
Xinyuan Lv$^{1,2}$ \quad
Zhen Zhao$^{2,\dagger}$ \quad
Bowei Zhang$^{1,2}$ \quad
Shuanghao Bai$^{2}$ \quad
Xinhua Wang$^{2}$ \\[4pt]
Shufang Zhang$^{3}$ \quad
Jian Tang$^{2}$ \quad
Lei Sun$^{1,\ddagger}$ \quad
Zhengping Che$^{2,\ddagger}$ \\[8pt]
{\normalsize
$^{1}$\,Nankai University \qquad
$^{2}$\,Beijing Innovation Center of Humanoid Robotics
}\\[3pt]
{\normalsize
$^{3}$\,Tianjin University
}\\[6pt]
{\small
$^{\dagger}$\,Project Lead \qquad
$^{\ddagger}$\,Corresponding Authors
}\\[6pt]
{\normalsize
\textbf{Project Page:}
\href{https://theia0001.github.io/rearview/}
{\texttt{https://theia0001.github.io/rearview/}}
}
}

\begin{document}
\maketitle

\begin{abstract}
World-action models (WAMs) generate robot actions from predictions of how a scene will evolve.
Most WAMs condition on only a short window of recent frames, which is insufficient for long-horizon humanoid whole-body manipulation.
As a humanoid turns its torso, task-relevant cues leave the head-camera view, and similar views recur at different task stages.
Retaining the full history is impractical, as context length and latency grow with the episode, and conditioning on every predicted future frame is costly and largely redundant.
Yet the next action usually depends on only a few past events and on the next key moment of the task.
We therefore propose \method, a humanoid WAM that learns to construct a fixed-size context for action generation.
For the past, a streaming memory with a fixed number of slots updates a slot only when new content is routed to it and a learned gate accepts the write, so early events persist at a constant memory size.
For the future, \method selects one key moment from the world model's prediction and feeds its latent frame to the policy without decoding it.
Both selections are learned from the action loss, without relevance annotations.
Because the selected moment changes slowly within a task stage, the world model can run asynchronously at a lower rate without stalling control.
Experiments on a suite of humanoid tasks show that \method improves the average stage-completion score by 24.3 points over the strongest baseline.
\end{abstract}    
\section{Introduction}
\label{sec:intro}

\begin{figure*}[t]
    \centering
    \includegraphics[width=0.98\textwidth]{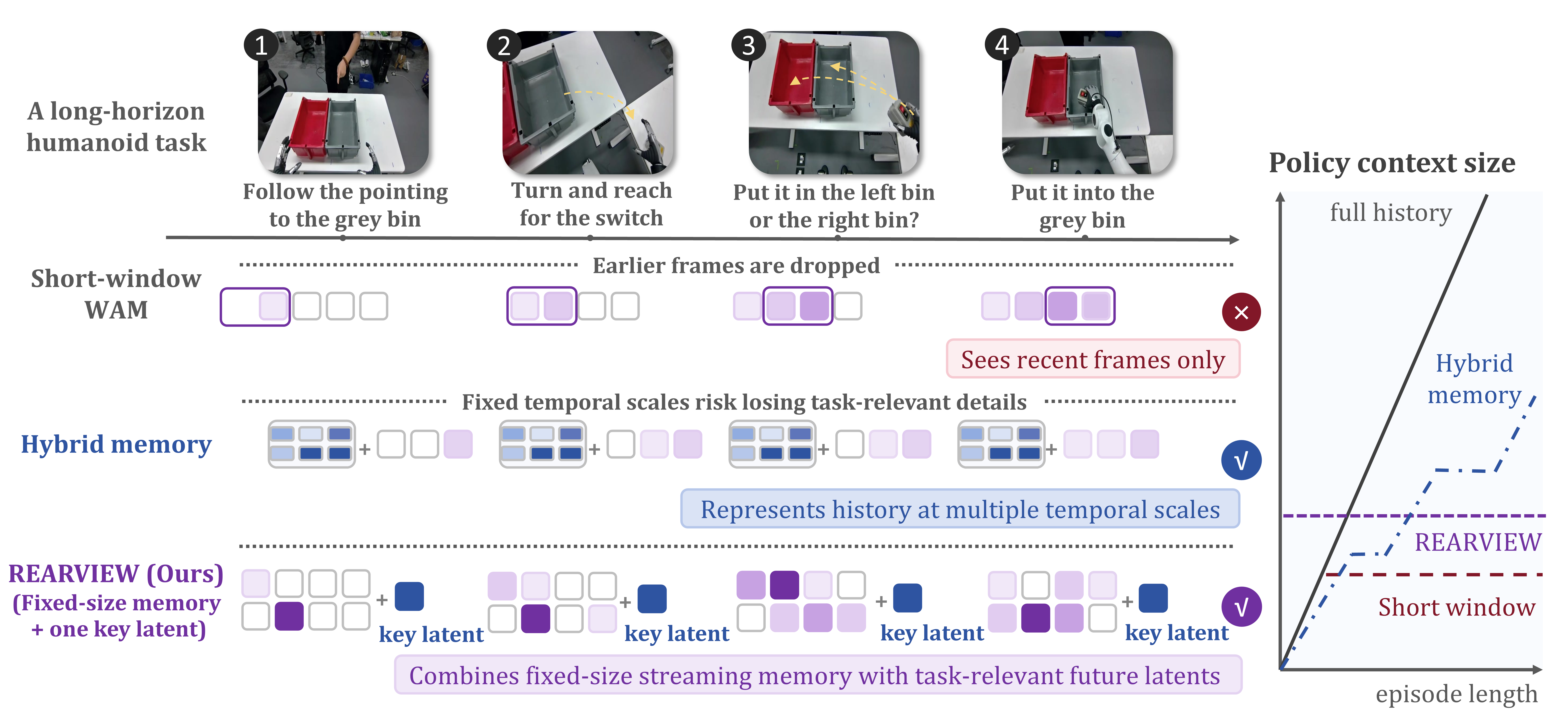}
    \vskip -0.12in
    \caption{
        \textbf{Long-horizon humanoid whole-body manipulation requires selective temporal context.}
        \textbf{Left:} The robot must place the switch into the container indicated earlier, but the pointing gesture is no longer visible at the placement stage.
        Current-observation and fixed-window policies can no longer access the cue, recurrent memories rewritten at every step may overwrite it, and hybrid short- and long-term memories rely on predefined consolidation rules rather than action-supervised writes~\citep{shi2025memoryvla}.
        \method retains the cue from the beginning of the episode and combines it with one selected future key moment to choose the correct container.
        \textbf{Right:} Full-history conditioning makes the context and inference cost grow with the episode, whereas \method keeps a fixed-size history and one selected future latent.
    }
    \label{fig:teaser}
    \vspace{-10pt}
\end{figure*}

Humanoid whole-body manipulation unfolds over extended interactions in which later actions often depend on much earlier observations: as the humanoid turns its torso to reach objects around it, task-relevant cues leave the view of its head-mounted camera, and visually similar observations recur at different task stages.
In Fig.~\ref{fig:teaser}, a human points to the target container, but the gesture is no longer visible when the robot must place the switch; when cooking rice, the robot returns to nearly the same view after each scoop, yet must either scoop again or close the lid.

World-action models (WAMs) couple video prediction with action generation~\citep{wu2024gr1,hu2025vpp,kim2026cosmospolicy,ye2026dreamzero,li2026lingbot}.
Compared with vision-language-action (VLA) models that map the current observation to actions~\citep{kim2024openvla,black2024pi_0, fan2025xr}, WAMs also anticipate how the scene will evolve, which has led to strong results in manipulation and in generalization to new tasks~\citep{kim2026cosmospolicy,ye2026dreamzero}.
However, most WAMs condition on only a short window of recent frames~\citep{wu2024gr1,hu2025vpp,kim2026cosmospolicy}, and recent whole-body humanoid VLAs act on the current observation alone~\citep{jiang2026wholebodyvla,wei2026psi0,hu2026openhlm}.
Neither design can recover a cue that has left its window, a limitation also identified by recent humanoid VLA studies~\citep{xue2025leverb,jiang2026wholebodyvla}, and future prediction does not help when the world model sees the same limited window as the policy.

A direct remedy is to keep more of the past.
LingBot-VA~\citep{li2026lingbot} stores the full history in a key-value cache, but its size and attention cost grow with the episode, which is hard to afford when the policy must run in real time next to a large video model.
Memory-augmented policies keep a bounded history instead: they retrieve key frames~\citep{sridhar2026memer,sobolmark2026bpp,shah2026halo}, compress the history into text or tokens~\citep{torne2026mem,shah2026prism}, or consolidate a memory bank~\citep{shi2025memoryvla,shi2026memoryvlapp}.
Many of them decide what to keep with hand-designed rules or a separate vision-language model (VLM) rather than with the action objective, and fixed-size recurrent states~\citep{pala2026membodied,jiang2026robottt}, which are learned end-to-end, rewrite the whole state at every step, so early events can fade.

The predicted future poses a complementary selection problem. A world model may produce multiple latent frames, each containing thousands of tokens, making it costly to condition the policy on all predicted frames, many of which carry highly redundant information. Existing approaches reduce or bypass future generation at inference time~\citep{yuan2026fastwam} or distill iterative denoising into a single step~\citep{lyu2026dido}, while other methods pass all predicted latents to the policy~\citep{shi2026memoryvlapp}. However, these approaches do not explicitly identify which predicted moment is most informative for the current action.

We argue that both problems call for selection, because the next action usually depends on only a few events, such as where an object was placed or when the next grasp will occur.
We therefore formulate long-horizon WAM control as selection under a fixed context budget: the policy context holds a few past events and one future moment, both chosen by modules trained with the action loss, without labels.
Following this formulation, we propose \method, a WAM for long-horizon humanoid whole-body manipulation that looks back selectively while predicting ahead (Fig.~\ref{fig:method_overview}).
For the past, \method maintains a streaming memory with a fixed number of slots.
Each new chunk of observations is compressed into a few tokens and routed to the slots, and a slot is rewritten only when it receives content and a learned gate accepts the write, so early events can survive many later updates while the memory size stays constant.
For the future, \method scores the latent frames predicted by the world model and passes the top-scoring frame to the policy without decoding it.
The scorer compares each frame with the present and with its neighbors, which exposes moments at which the predicted motion changes direction, such as a grasp or a release.
Because this moment changes slowly within a task stage, the world model can run asynchronously in a slower loop, and the policy never waits for it.

We evaluate \method on a suite of humanoid manipulation tasks. On these tasks, \method improves the average stage-completion score from 57.8\% for the strongest baseline to 82.1\%. Ablations show that memory and key-moment selection each contribute
55.8 and 20.0 percentage points, respectively, and asynchronous execution
reduces the blocking replanning latency from 1051.7~ms to 369.8~ms, with only a slight decrease
in the mean stage-completion score.

Our main contributions are as follows:
\begin{itemize}
    \item We formulate long-horizon WAM control as selection under a fixed context budget, in which both what to retain from the past and which future moment to use are learned from the action loss.

    \item We propose a streaming slot memory with selective writes: routing decides where new content goes, and a learned gate decides whether a slot accepts it, so early events can persist at a constant cost per step.

    \item We propose a label-free key-moment selector that passes one undecoded predicted latent frame to the policy, and run the world model asynchronously so that a real-time policy can use it without waiting.

    \item On a suite of humanoid tasks with delayed cues or aliased stages, \method raises the average stage-completion score from 57.8\% for the strongest baseline to 82.1\%, and asynchronous execution reduces the blocking replanning latency by 64.8\%.
\end{itemize}

\section{Related Work}
\label{sec:related}

\paragraph{World-action models.}
World-action models (WAMs) augment robot policies with predictions of how the visual world will evolve.
Early methods generate future videos or subgoal images and convert them into actions~\citep{du2023unipi,black2024susie}, whereas later methods condition the policy on predictive features of a video model~\citep{wu2024gr1,hu2025vpp} or generate video and actions jointly~\citep{kim2026cosmospolicy,ye2026dreamzero,li2026lingbot}.
Their inference cost has motivated efficiency strategies: Fast-WAM~\citep{yuan2026fastwam} removes future generation at test time, DIDO~\citep{lyu2026dido} distills it into one step, and LingBot-VA~\citep{li2026lingbot} overlaps prediction with execution.
These approaches change how the future is generated or scheduled, whereas the temporal context of the policy remains fixed by the architecture: most WAMs use a short recent window, and LingBot-VA retains an episode-growing key-value cache.
Keyframes have also been discovered without temporal annotations for video prediction and planning~\citep{jayaraman2019tap,pertsch2020keyin}, but with a predictive objective; \method selects one predicted key moment with the action objective and passes it to the policy as an undecoded latent.
\paragraph{Memory for robot policies.}

Most memory-augmented policies are hybrid: they complement recent observations with a long-term store.
MemER~\citep{sridhar2026memer} and HALO~\citep{shah2026halo} retrieve past frames with VLM guidance, BPP~\citep{sobolmark2026bpp} keeps key frames selected by an off-the-shelf VLM, MEM~\citep{torne2026mem} summarizes the past in text, PRISM~\citep{shah2026prism} compresses it into compact tokens, and MemoryVLA~\citep{shi2025memoryvla} merges similar entries of a memory bank.
In many of these methods, what enters the store is decided by hand-designed rules or a separate VLM rather than by the action objective.
Fixed-size recurrent states~\citep{pala2026membodied,jiang2026robottt} are learned end-to-end but rewrite the whole state at every step, so early events can fade.
The closest work, MemoryVLA++~\citep{shi2026memoryvlapp}, also combines a memory of the past with a predicted future, but it consolidates memory by feature similarity and attends to all latents imagined by a frozen world model.
In contrast, \method learns sparse slot writes from the action loss, passes a single selected future latent to the policy, and fine-tunes its world model across action loss.
Our write rule builds on Slot Attention~\citep{locatello2020slot} and Recurrent Independent Mechanisms~\citep{goyal2021rim}, in which slots or modules compete for inputs, adding a per-slot gate that decides whether a slot accepts its routed content.

\paragraph{Humanoid whole-body VLAs and WAMs.}
Humanoid whole-body manipulation requires coordinating the torso, arms, and hands while keeping balance.
Whole-body controllers~\citep{he2024omnih2o,fu2024humanplus,ze2025twist} and teleoperation systems~\citep{cheng2024opentelevision,ben2025homie,zhong2025humanoidexo} provide low-level control and demonstrations for learning humanoid policies~\citep{fu2024humanplus,ze2025idp3}.
Recent humanoid VLAs and WAMs build on these systems: GR00T N1~\citep{nvidia2025gr00t} and $\Psi_0$~\citep{wei2026psi0} pair a VLM with a flow-based action expert, LeVERB~\citep{xue2025leverb} and WholeBodyVLA~\citep{jiang2026wholebodyvla} learn latent actions executed by a low-level controller, OpenHLM~\citep{hu2026openhlm} maps pixels and language to all joints, Holo-M~\citep{shao2026holom} tokenizes actions by body part, and WholeBodyWAM~\citep{zhang2026wholebodywam} couples video, motion, and action experts.
These models advance whole-body coordination and prediction but condition on the current observation or a short history; \method complements them with a fixed-size memory of the past and one selected moment of the predicted future.

\section{Method}
\label{sec:method}

% \begin{figure*}[t]
%     \centering
%     \includegraphics[width=0.98\textwidth]{figures/overview.pdf}
%     \caption{
%         Overview of \method.
%         (a)~Streaming memory.
%         Each new chunk is compressed into a few tokens, written into 32 slots
%         with selective writes, and read out as history tokens $h_t$.
%         (b)~Key-moment lookahead.
%         The world model predicts future latent frames, and a scorer rates them.
%         The latent $z^\star_t$ of the top-rated frame is placed in a buffer.
%         This branch runs asynchronously in a slower loop.
%         (c)~Policy.
%         The VLA reads a fixed-size context and generates the action chunk
%         $A_t$ with a flow-matching head.
%         The robot executes $A_t$, and new observations stream back in.
%     }
%     \label{fig:method_overview}
%     \vspace{-2mm}
% \end{figure*}
\begin{figure*}[t]
    \centering
    \includegraphics[width=0.98\textwidth]{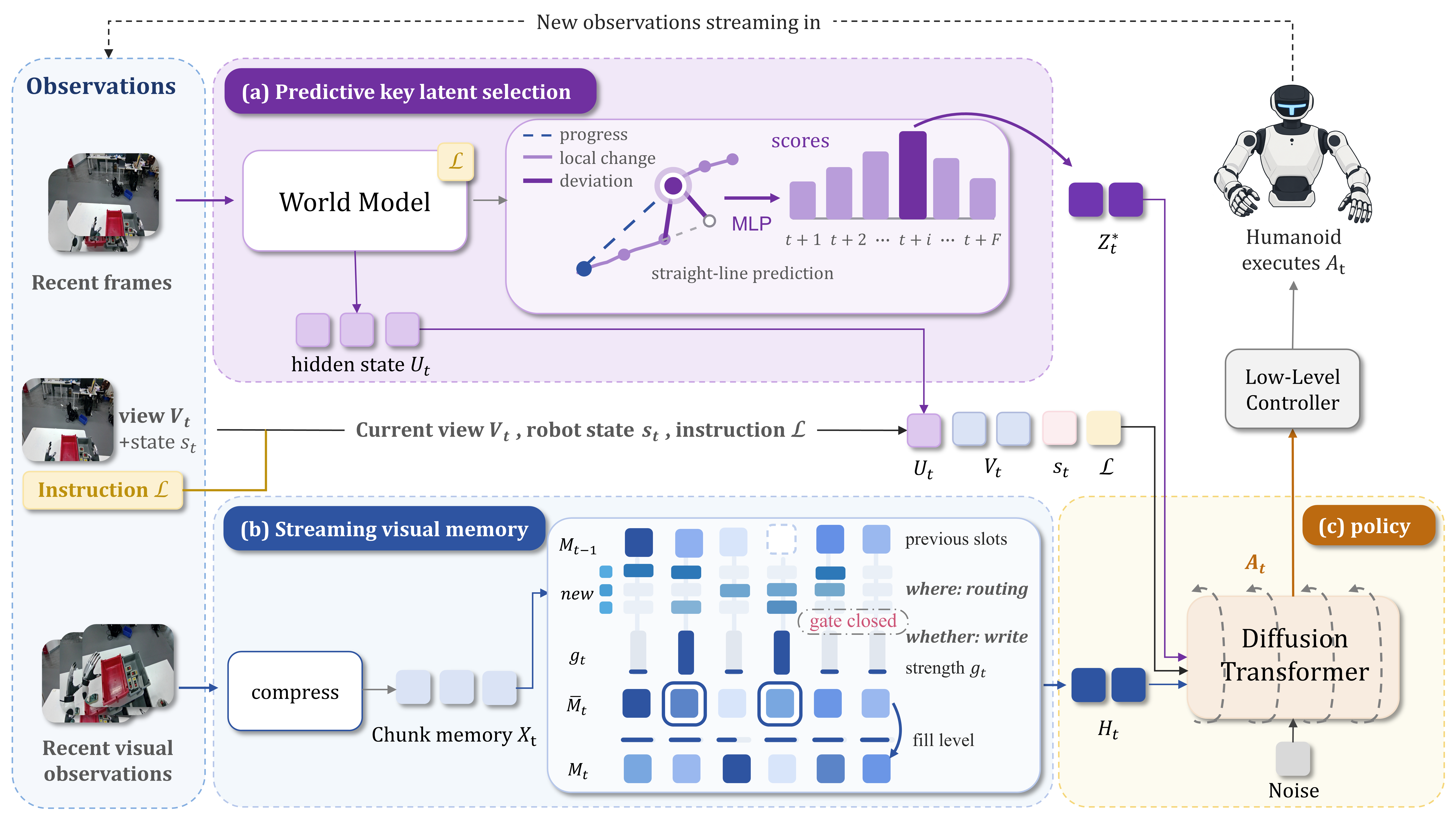}
    \vskip -0.08in
    \caption{
        \textbf{Overview of \method.}
        (a)~Key-moment lookahead (slow loop).
        The world model predicts future latent frames $\hat z_1,\dots,\hat z_F$ from recent frames.
        A scorer compares each frame with the present and with its neighbors; the deviation from a straight-line extrapolation is large where the predicted motion changes direction.
        The latent $z^\star_t$ of the top-scoring frame is written to a buffer without being decoded.
        During training, the selection is hard in the forward pass and soft in the backward pass.
        (b)~Streaming memory (fast loop).
        Each new chunk $C_t$ is compressed into a few tokens and routed to the slots (\emph{where} to write).
        The write strength $g_t$ combines the routed mass with a learned gate (\emph{whether} to write), so a slot can receive content and still be kept.
        Learnable queries read the slots into history tokens $H_t$.
        (c)~Policy.
        A DiT-based flow-matching policy module produces the action chunk $A_t$, which the robot executes while new observations stream back.
    }
    \label{fig:method_overview}
    \vspace{-2mm}
\end{figure*}

\method conditions the policy of a WAM on a fixed-size context and learns what enters it (Fig.~\ref{fig:method_overview}).
We define this context in Sec.~\ref{sec:setup}, describe how a streaming slot memory summarizes the past (Sec.~\ref{sec:memory}) and how a selector extracts one key moment from the predicted future (Sec.~\ref{sec:future}), and then present end-to-end training (Sec.~\ref{sec:action}) and asynchronous execution (Sec.~\ref{sec:async}).
The appendix provides further implementation details.

\subsection{Problem Setup}
\label{sec:setup}

We study language-conditioned humanoid whole-body manipulation.
At decision step $t$, the robot observes an image $V_t$ from its head camera and its proprioceptive state $s_t$, follows an instruction $L$, and outputs a chunk $A_t$ of $K$ whole-body commands that a low-level controller executes.
While the previous chunk is executed, the camera records new frames, which form the latest observation chunk $C_t$.
Instead of only the last few frames, \method conditions its policy on
\begin{equation}
    A_t \sim \pi_\theta\big(\cdot \mid V_t,\,s_t,\,L,\,U_t,\,H_t,\,z^\star_t\big)
    \label{eq:policy}
\end{equation}
where $U_t$ denotes the hidden states that the world-model backbone produces for $V_t$ and $L$, $H_t$ denotes $N_h$ history tokens read from a streaming memory, and $z^\star_t$ is the latent frame of one key moment predicted by the world model.
We write $o_t$ for this tuple; all its elements have a fixed size, so the context and the inference cost of $\pi_\theta$ do not depend on the episode length.

\subsection{Streaming Memory with Selective Writes}
\label{sec:memory}

The memory should retain a few decisive events over an episode of arbitrary length at a constant cost per step.
It consists of $N$ slots $M_t\in \mathbb{R}^{N\times d}$ that start from the same learned vector, with a learned identity embedding per slot to break the symmetry (Fig.~\ref{fig:method_overview}b).
Each slot $n$ also keeps a fill level $u_{t,n}\in[0,1]$, which starts at zero and tracks how much content the slot has received.

\paragraph{Compression and routing.}

Following Perceiver~\citep{jaegle2021perceiver}, $N_c$ learnable queries cross-attend to the visual features of $C_t$ and produce chunk tokens $X_t \in \mathbb{R}^{N_c \times d}$.
Two Transformer layers then jointly encode the previous slots, each with its identity embedding, and the chunk tokens, yielding $\bar M_t$ and $\bar X_t$, so that new content can be compared with what is already stored.
Each encoded token $\bar x_{t,i}$ is distributed over the slots with routing weights $R_{t,in}\ge 0$, $\sum_{n}R_{t,in}=1$, so the slots compete for tokens as in Slot Attention~\citep{locatello2020slot}, and slot $n$ receives
\begin{equation}
    c_{t,n}=\frac{1}{r_{t,n}}\sum_{i=1}^{N_c} R_{t,in}\,\phi(\bar x_{t,i}),
    \quad
    r_{t,n}=\sum_{i=1}^{N_c} R_{t,in}
    \label{eq:routing}
\end{equation}
where $\phi$ is a learned projection and the routed mass $r_{t,n}$ measures how much content the slot receives.

\paragraph{Gated write.}
Receiving content should not force a slot to change, since the slot may hold an early event that the task still needs.
We therefore scale the update of each slot by a write strength $g_t\in[0,1]^N$ that combines the routed mass $r_t=(r_{t,1},\dots,r_{t,N})$ with a learned gate:
\begin{align}
    g_t&=\min(r_t,1)\odot\sigma\big(f_{\mathrm{gate}}(\bar M_t)\big)
    \label{eq:gate}\\
    M_t&=(1-g_t)\odot M_{t-1}+g_t\odot\tilde M_t
    \label{eq:write}
\end{align}
where $f_{\mathrm{gate}}$ is a per-slot gate head, $\sigma$ is the logistic function, $g_t$ is broadcast over the feature dimension, and the proposal $\tilde M_t=f_{\mathrm{upd}}(c_t,M_{t-1})$ comes from a GRU cell~\citep{cho2014gru} shared across slots.
The GRU's own update gate is not tied to the routing, so without $g_t$ every slot would change at every step.
With $g_t$, a slot is strongly written only if it receives content and its gate, which sees both the slot and the new content through $\bar M_t$, is open; otherwise the slot is copied unchanged.
An early event can therefore persist through many later writes, and each write processes a fixed number of $N+N_c$ tokens regardless of the episode length.

\paragraph{Readout and fill regularizer.}
$N_h$ learnable queries read the slots by cross-attention and return the history tokens $H_t\in \mathbb{R}^{N_h\times d}$.
The fill level accumulates the write strength and never decreases, and adding $\log u_{t,n}$ to the attention logits of slot $n$ makes the readout ignore slots that have not yet received content.
Since nothing above prevents the model from repeatedly overwriting the same few slots, we penalize writes into filled slots:
\begin{equation}
    \mathcal{L}_{\text{fill}}=\frac{1}{TN}\sum_{t=1}^{T}\sum_{n=1}^{N}\operatorname{sg}(u_{t-1,n})\,g_{t,n}
    \label{eq:fill_loss}
\end{equation}
where $T$ is the number of chunks in a training sequence and $\operatorname{sg}$ stops the gradient.
Writing into an empty slot is free, so new content goes to unused slots first, and a filled slot is overwritten only when the action loss favors it.

\subsection{Key-Moment Lookahead}
\label{sec:future}

\paragraph{World model.}
We build the world model on Cosmos-Predict2-2B-Video2World~\citep{agarwal2025cosmos} and fine-tune it with LoRA~\citep{hu2022lora}.
From the $T_o$ most recent frames and $L$, it predicts $F$ future latent frames $\hat z_1,\dots,\hat z_F$, each a grid of $P$ tokens in the latent space of the frozen Cosmos VAE.
It only models how the scene evolves; relating the prediction to the robot state and the history is left to the policy, which keeps the world model independent of the fast control loop (Sec.~\ref{sec:async}).

\paragraph{Why a single moment.}
Passing all $F$ frames to the policy would add $FP$ tokens to its context, and neighboring frames are nearly identical.
Like a subgoal image~\citep{black2024susie}, one frame at a decisive moment, such as a grasp or a release, tells the policy where the current stage is heading; unlike a fixed-horizon subgoal, this moment may be near or far, so \method learns which frame to select.

\paragraph{Key-moment scoring.}
Whether a frame is a key moment depends on how it relates to the present and to its neighbors.
Let $\mu_k$ be the token average of $\hat z_k$, $\mu_0$ that of the current frame, and $\delta_k=\mu_k-\mu_{k-1}$.
A small MLP $f_{\mathrm{score}}$, which also receives a learned embedding of $k$, scores each predicted frame $k=1,\dots,F$:
\begin{equation}
    \ell_k=f_{\mathrm{score}}\big(\mu_k,\ \mu_k-\mu_0,\ \delta_k,\ \delta_k-\delta_{k-1}\big)
    \label{eq:score}
\end{equation}
The three difference terms are the progress from the present, the local change, and the deviation $\delta_k-\delta_{k-1}=\mu_k-(2\mu_{k-1}-\mu_{k-2})$ from a linear extrapolation of the two preceding frames, which is large where the predicted motion changes direction, as at a contact or a release (Fig.~\ref{fig:method_overview}a).
For $k=1$, $\delta_0=\mu_0-\mu_{-1}$ uses the previously observed frame, so the first prediction is compared with the observed motion.

\paragraph{Label-free selection.}
No label indicates which frame to select, yet the policy should see exactly one frame during training, as at test time, and the action loss must still reach the scorer.
We satisfy both requirements with the straight-through Gumbel estimator~\citep{bengio2013estimating,jang2017gumbel,maddison2017concrete}:
\begin{equation}
    z^\star_t=\sum_{k=1}^{F} w_k\,\hat z_k,
    \quad
    w=\bar w+\tilde w-\operatorname{sg}(\tilde w)
    \label{eq:gumbel}
\end{equation}
where $\bar w$ is the one-hot vector of the largest entry of $\ell+\eta$, with $\ell=(\ell_1,\dots,\ell_F)$ and i.i.d.\ Gumbel noise $\eta$, and $\tilde w=\operatorname{softmax}\big((\ell+\eta)/\gamma\big)$ with temperature $\gamma$.
The forward pass thus uses exactly one predicted frame, and the backward pass reaches the scores through $\tilde w$; at test time, $\eta=0$.
Because the world model is still trained on all $F$ frames, every frame remains a meaningful prediction, and the Gumbel noise keeps exploring rarely selected frames, which helps prevent the selection from collapsing onto a few positions.

\subsection{Policy and Training}
\label{sec:action}

The policy adopts the DiT flow-matching action head of GR00T N1~\citep{nvidia2025gr00t,lipman2023flow}.
Each element of $o_t$ is projected to the token width of the action head, with the key latent first resampled to a fixed number of tokens, and the action head attends to all of them.
Given a ground-truth chunk $A_t$, Gaussian noise $\xi\sim\mathcal{N}(0,I)$, and a flow time $\tau\in[0,1]$, let $A_t^\tau=\tau A_t+(1-\tau)\xi$; the action head $v_\theta$ is trained to predict the velocity $A_t-\xi$:
\begin{equation}
    \mathcal{L}_{\text{act}}=\mathbb{E}_{\tau,\xi}
    \big\|\,v_\theta\big(A_t^\tau,\tau;\,o_t\big)-(A_t-\xi)\big\|^2
    \label{eq:flow}
\end{equation}
The gradient of $\mathcal{L}_{\text{act}}$ reaches the memory through $H_t$, and the scorer and the LoRA parameters of the world model through $z^\star_t$, so the world model learns to predict frames that are useful for control, not only frames that look right.
We train all components jointly with
\begin{equation}
    \mathcal{L}=\mathcal{L}_{\text{act}}+\lambda_{\text{wm}}\mathcal{L}_{\text{wm}}+\lambda_{\text{fill}}\mathcal{L}_{\text{fill}}
    \label{eq:total_loss}
\end{equation}
where $\mathcal{L}_{\text{wm}}$ is the original world-model objective on all $F$ frames; the Cosmos VAE is frozen, and the other pretrained components are fine-tuned with LoRA.
Since $\mathcal{L}_{\text{fill}}$ ignores slot contents and $\mathcal{L}_{\text{wm}}$ ignores the selection, both what the memory retains and which moment is selected are learned from the action loss.
Because the memory is recurrent, each training sample is a sequence of consecutive chunks from one episode (Appendix~\ref{app:training}).

\begin{figure*}[t]
\centering
\includegraphics[width=\textwidth]{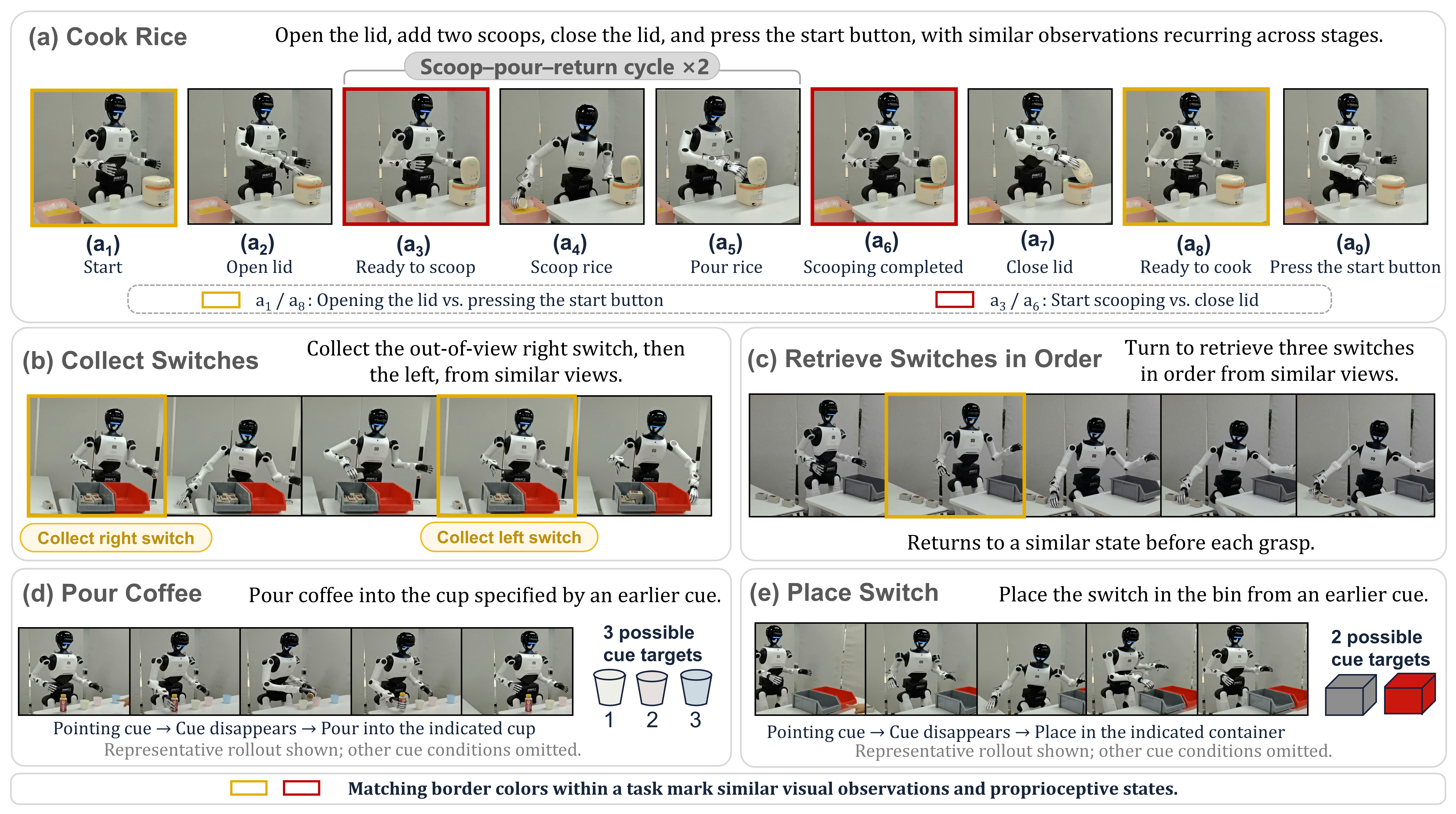}
\vskip -0.1in
\caption{\textbf{Five real-world whole-body manipulation tasks.} (a--c) Similar visual observations and proprioceptive states require different continuations depending on task progress. (d--e) An earlier pointing cue selects the target among three cups or two containers. Matching border colors mark similar observations within a task. Repeated intermediate steps and alternative cue conditions are omitted for clarity.}
\label{fig:real_world_tasks}
\end{figure*}

\subsection{Asynchronous Execution}
\label{sec:async}

The world model is much slower than the policy, so running both in one loop would limit the control rate to that of the world model.
\method therefore runs them in two asynchronous loops that share a buffer.
The slow loop takes the latest frames, predicts the future, selects the key moment, and writes its latent to the buffer.
The fast loop runs at the policy rate: at each step, it writes the latest chunk into the memory, reads the history tokens, takes the newest key latent from the buffer, and generates the next action chunk without blocking on the slow loop.
The key latent may thus lag by up to one prediction cycle, while the current view, the robot state, and the memory are always up to date.
We expect this lag to matter little because the key moment describes where the current stage is heading, which changes more slowly than the robot state; it matters most when the selected moment is near, and Sec.~\ref{sec:asynchronous_execution} measures the age of the key latent.
As in dual-system VLAs~\citep{nvidia2025gr00t} and asynchronous action chunking~\citep{black2025rtc,li2026lingbot}, a slow model is paired with a fast controller, but here the slow component is the world model, and the memory stays in the fast loop so that the history is never stale.

% \section{Experiments}
% \label{sec:experiments}

\begin{table*}[t]
\centering
\caption{Real-world SCS (\%) over 12 rollouts per task. Cue Avg., Stage Avg., and All Avg. are unweighted averages over the two early-cue tasks, the three aliased-stage tasks, and all five tasks, respectively.}
\vskip -0.1in
\label{tab:real_world_results}
\footnotesize
\setlength{\tabcolsep}{4pt}
\begin{tabular}{lcccccccc}
\toprule
& \multicolumn{3}{c}{Early-Cue Tasks} & \multicolumn{4}{c}{Aliased-Stage Tasks} & Overall \\
\cmidrule(lr){2-4}\cmidrule(lr){5-8}\cmidrule(lr){9-9}
Method & \shortstack{Pour\\Coffee} & \shortstack{Place\\Switch} & \shortstack{Cue\\Avg.} & \shortstack{Cook\\Rice} & \shortstack{Collect\\Switches} & \shortstack{Retrieve Switches\\in Order} & \shortstack{Stage\\Avg.} & \shortstack{All\\Avg.} \\
\midrule
$\Psi_0$~\cite{wei2026psi0} & 61.1 & 56.3 & 58.7 & 45.8 & 62.5 & 61.1 & 56.5 & 57.4\\
GR00T N1.7~\cite{nvidia2025gr00t} & 42.3 & 57.1 & 49.7 & 26.7 & 41.7 & 54.2 & 40.9 & 44.4 \\
Fast-WAM~\cite{yuan2026fastwam} & 31.3 & 45.8 & 38.6 & 13.3 & 12.5 & 66.7 & 30.8 & 33.9 \\
MemoryVLA~\cite{shi2025memoryvla} & 53.1 & 62.5 & 57.8 & 36.7 & 64.6 & 72.2 & 57.8 & 57.8 \\
\midrule
\method & 84.3 & 83.3 & 83.8 & 82.5 & 81.3 & 79.2 & 81.0 & 82.1 \\
\bottomrule
\end{tabular}
\end{table*}

\providecommand{\exptodo}[1]{\textbf{[TODO: #1]}}
\section{Experiments}
\label{sec:experiments}
We evaluate \method on a suite of real-world whole-body manipulation tasks. 
The experiments examine task performance, history-dependent decisions, memory writes and key-moment selection, the contributions of memory and future conditioning, and asynchronous execution.

\subsection{Experimental Setup}
\paragraph{Platform and training.}
Real-world experiments use a Tien Kung humanoid with egocentric RGB observations, language instructions, and proprioception recorded at 30~Hz. We use a 32-dimensional state and a 22-dimensional action representation. The policy predicts 100 commands and executes the first 40 before replanning. We collect 619 demonstrations across five tasks and train one policy per task. All methods use the same task demonstrations and preprocessing. Training configurations are provided in Appendix~\ref{app:experimental_setup}.

\paragraph{Baselines and evaluation.}
We compare with the memory-augmented VLA MemoryVLA~\cite{shi2025memoryvla}, the world-action model Fast-WAM~\cite{yuan2026fastwam}, and the humanoid foundation VLAs GR00T N1.7~\cite{nvidia2025gr00t} and $\Psi_0$~\cite{wei2026psi0}, all fine-tuned on the same demonstrations. Each method is evaluated in 12 physical rollouts per task from the same initial layouts. We report the Stage-Completion Score (SCS): each stage receives 0 for an incorrect or absent decision, 0.5 for a correct decision followed by execution failure, and 1 for successful completion. Scores are averaged over stages and rollouts and expressed as percentages; the overall score averages the five tasks equally. If lid opening fails in Cook Rice, that stage receives zero and an operator opens the lid before autonomous evaluation continues. Appendix~\ref{app:stage_scoring} specifies the scoring protocol.

\begin{figure*}[t]
    \centering
    \includegraphics[width=\textwidth]{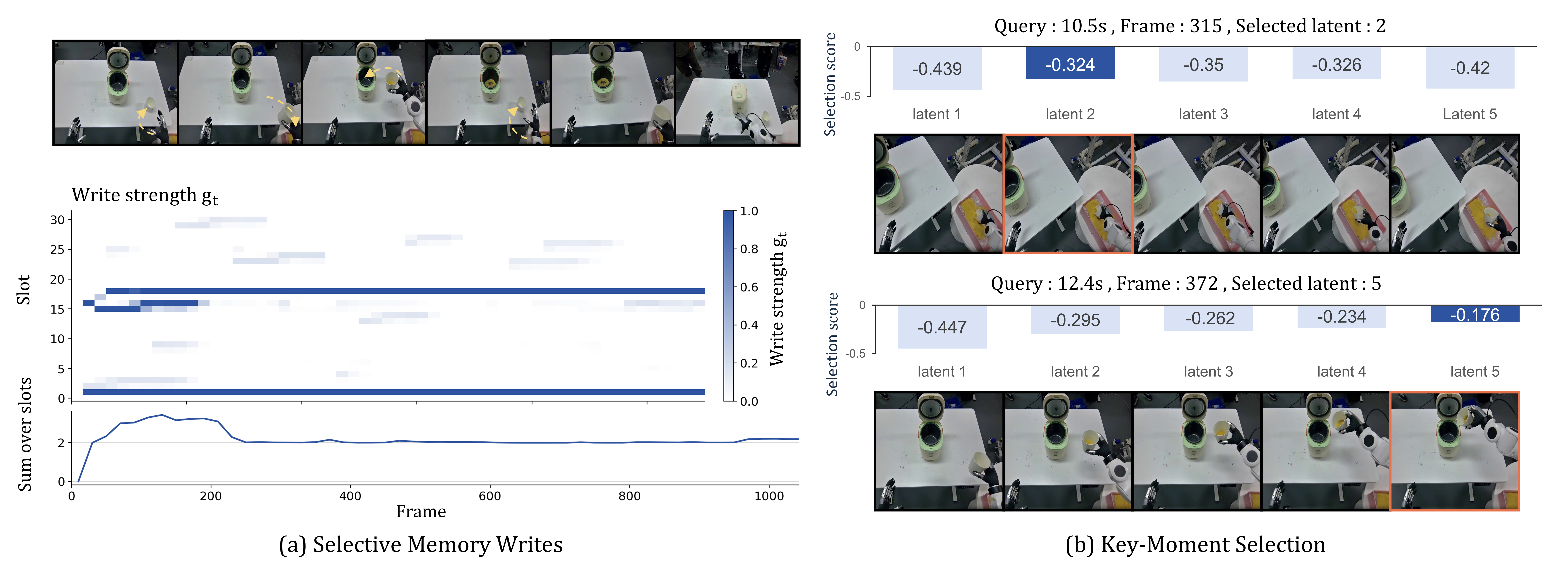}
    \vskip -0.15in
    \caption{
        \textbf{Selective memory writes and key-moment selection
        on Cook Rice.}
        (a) Left: input observations, per-slot effective write strength
        $g_{t,n}$, and total write strength $\sum_n g_{t,n}$ along
        the task timeline.
        Two slots are rewritten at nearly every step, a few slots are written early and then preserved, and the other slots receive only brief, weak writes.
        (b) Right: scores and decoded visualizations of the candidate future
        latents at queries made at 10.5\,s and 12.4\,s.
        Orange borders mark the selected candidates:
        latent 2 depicts scooping, whereas latent 5 depicts pouring,
        illustrating selection beyond a fixed final-frame rule.
    }
    \label{fig:selection_and_writes}
\end{figure*}

\subsection{Real-World Evaluation}
\label{sec:real_world_evaluation}

\paragraph{Tasks.}
We evaluate five tasks with two forms of history dependence.
Pour Coffee and Place Switch require choosing a target specified by an
earlier pointing cue that has left view.
Cook Rice, Collect Switches, and Retrieve Switches in Order revisit similar
observations at different stages, requiring history to determine the next
operation.
Cook Rice is particularly challenging: the robot must perform exactly two
scoop--pour--return cycles, close the lid, and activate the cooking switch,
despite similar observations recurring before the scoops and before lid
opening versus switch activation.

\paragraph{Results.}
Table~\ref{tab:real_world_results} shows that \method achieves the highest
% overall SCS across the five tasks.
SCS on every task, with an average of 82.1\%, 24.3 points above the
strongest baseline, MemoryVLA.
SCS rewards both history-dependent decisions and physical manipulation,
including shared prefixes such as grasping the bottle or switch.
Consequently, methods without explicit memory can obtain substantial stage
credit even when their subsequent target selection is incorrect.
After the cue disappears, $\Psi_0$, Fast-WAM, and GR00T N1.7 exhibit a
preference for the middle cup in Pour Coffee, rather than adapting their
target choice to the earlier cue.

MemoryVLA performs well on Collect Switches and Retrieve Switches in Order,
but exhibits stage-transition errors in Cook Rice: it may reopen the lid
after closing it instead of activating the switch, and occasionally performs
too many or too few scoops.
A possible explanation is that consolidating history by feature similarity
does not directly ensure preservation of how many times an operation has
occurred or which stage has been reached.
Visually similar events can therefore remain difficult to distinguish when
they require different continuations.

\subsection{History-Conditioned Behavior}
\label{sec:history_conditioned_behavior}

We test whether changing memory alters behavior while holding the current
RGB observation, proprioception, instruction, and future key latent fixed
at the intervention query.
Memory is reconstructed by replaying recorded historical images.
We evaluate two interventions on Cook Rice.
The first intervenes upon returning to $a_3$ after one completed
$a_3$--$a_5$ cycle, testing whether the policy completes exactly one
additional cycle before closing the lid.
The second intervenes at $a_8$, testing whether the policy proceeds
to $a_9$ to activate the start button rather than returning to $a_2$
to reopen the lid.
The robot correctly executes the history-consistent continuation in
5/5 trials for each test (Fig.~\ref{fig:memory_intervention} in the
supplementary material).
These results indicate that the memory learns to retain task-relevant history through action supervision, without explicit labels of what
to remember, helping the policy generate correct actions.
Intervention details and visualizations are provided in
Appendix~\ref{app:memory_intervention}
(Fig.~\ref{fig:memory_intervention}).

\subsection{Key-Moment Selection and Memory Writes}
\label{sec:selection_and_writes}

Figure~\ref{fig:selection_and_writes}(a) visualizes the effective
memory write strength on Cook Rice.
Writes are concentrated in a few slots: two slots are rewritten at nearly every step, a few slots are written strongly early in the episode and are rarely written afterwards, and the remaining slots receive only brief, weak writes.
After the initial phase, the total write strength therefore stays at about two slots per step, and most slots keep their contents over long intervals, which is the intended effect of selective writes.
This behavior emerges without annotations of task stages or relevant
historical events, and together with the history interventions in
Sec.~\ref{sec:history_conditioned_behavior}, it indicates that the memory preserves task-relevant history rather than overwriting it at every step.

Figure~\ref{fig:selection_and_writes}(b) examines which predicted
future moment is passed to the action policy.
Orange borders identify the visualizations corresponding to the
selected latents.
At the 10.5\,s query, the selector chooses latent 2, depicting
scooping, rather than the final latent in the prediction window.
At the 12.4\,s query, it instead selects latent 5, depicting pouring.
The selected temporal position therefore changes with the current
operation: the policy receives a scooping target in the former case
and a pouring target in the latter.
This illustrates the purpose of learned key-moment selection:
providing a stage-appropriate intermediate target rather than imposing
a fixed prediction endpoint.
Together, the two visualizations show that \method keeps most of its
memory unchanged over long intervals and selects a target for the
upcoming operation from the predicted future.

\subsection{Component Ablations}
\label{sec:ablations}

\begin{table}[t]
\centering
\caption{Component ablations on Cook Rice. All variants are independently retrained under matched settings.}
\label{tab:component_ablation}
\small
\vskip -0.1in
\begin{tabular}{lc}
\toprule
Variant & SCS (\%) $\uparrow$ \\
\midrule
\method (full) & 82.5 \\
Final Latent & 63.3 \\
w/o Key Latent & 62.5 \\
w/o Memory & 26.7 \\
w/o Both & 23.3 \\
\bottomrule
\end{tabular}
\end{table}

We independently retrain Cook Rice variants under matched data, training,
and evaluation settings (Table~\ref{tab:component_ablation}).
Removing memory produces the largest reduction in SCS, from 82.5\% to 26.7\%, while removing the key latent lowers it to 62.5\%.
Final Latent retains memory but replaces the selected future with the last
temporal position of the predicted video latent sequence.
Its SCS (63.3\%) is close to removing future conditioning, indicating that
the choice of future moment matters.
During back-and-forth motions, this variant sometimes begins returning
before reaching the intended endpoint.
A possible explanation is that the fixed prediction endpoint has already
entered the return phase, making it poorly aligned with the approach,
contact, or pouring operation currently being executed.
This behavior is consistent with the visualization in
Sec.~\ref{sec:selection_and_writes}, where the selected future moment
changes with the current operation.
Together, these results support that the policy uses the selected latent
as an intermediate target cue.

\subsection{Asynchronous Execution}
\label{sec:asynchronous_execution}

% Keep the original latency table here, with all numbers unchanged.
% Table label: tab:inference_efficiency
\begin{table}[t]
    \centering
    \caption{
        Synchronous versus asynchronous execution on a single RTX~5090.
        Lower blocking latency is better.
    }
    \label{tab:inference_efficiency}
    \small
    \vskip -0.1in
    \setlength{\tabcolsep}{4.5pt}
    \begin{tabular}{lcc}
        \toprule
        Metric & Sync. & Async. \\
        \midrule
        World-model latency (ms)
            & 935.6 & 1056.8 \\
        Action-policy latency (ms)
            & 100.1 & 352.9 \\
        Blocking replanning latency (ms)
            & 1051.7 & \textbf{369.8} \\
        Latent age (mean/max, s)
            & 1.05/1.10 & 1.89/2.25 \\
        \bottomrule
    \end{tabular}
\end{table}

We compare synchronous and asynchronous execution using the same trained
model through offline replay on a single RTX 5090
(Table~\ref{tab:inference_efficiency}).
The synchronous variant waits for a new world-model prediction before
each policy query; the asynchronous variant uses the latest available
key latent.
Asynchronous execution reduces the blocking replanning latency from
1051.7\,ms to 369.8\,ms (64.8\%) while increasing the mean latent age from 1.05\,s to 1.89\,s.
Individual module latencies increase under concurrent execution because
the world model and policy share GPU resources and serialize access to
the shared VAE encoder.
Nevertheless, overlapping future prediction with policy execution reduces
the time each replanning query must wait.
\section{Conclusion}
\label{sec:conclusion}

We presented \method, a world-action model for long-horizon humanoid
manipulation under a fixed temporal context budget. \method uses
selective slot writes to retain relevant past events and selects one
key moment from the predicted future for action generation. 
We evaluate the approach on five real-world tasks that require retaining
out-of-view cues or disambiguating perceptually similar task stages.
The results show an improvement of 24.3 percentage points
in the average stage-completion score over the strongest
baseline, while the asynchronous design reduces the blocking
replanning latency from 1051.7~ms to 369.8~ms.
These results demonstrate the value of selecting
task-relevant temporal information rather than conditioning the policy
on either no history or an indiscriminately growing context.

\section*{LLM Usage Statement}

We used ChatGPT (OpenAI) to assist with language editing,
refinement of related-work descriptions,
code refinement, and figure presentation. It also checked the consistency of notation, terminology, and reported numbers, and fixed LaTeX formatting issues.
The authors reviewed and verified all AI-assisted content
and take full responsibility for the submitted work.

{
    \small
    \bibliographystyle{ieeenat_fullname}
    \bibliography{main}
}

\clearpage
\setcounter{page}{1}
\maketitlesupplementary
\appendix

\section{Streaming Memory: Additional Details}
\label{app:memory}

We use $N=32$ slots of width $d$ and index them by $n$.
At the start of an episode, every slot holds the same learned vector, and all fill levels are zero.
$E\in R^{N\times d}$ stacks the slot identity embeddings.

\paragraph{Compression.}
$N_c=8$ learnable queries cross-attend to the visual features of the latest 20-frame chunk $C_t$ and return the chunk tokens $X_t\in R^{N_c\times d}$.
The visual features are extracted by a frozen DINOv2 ViT-S/14 encoder~\citep{oquab2023dinov2}.

\paragraph{Joint encoding.}
The two Transformer encoder layers take the concatenation $[M_{t-1}+E;\,X_t]$ as input.
The outputs at the slot positions form $\bar M_t$, and the outputs at the chunk positions form $\bar X_t$.
Without slot identity embeddings, identically initialized slots would remain symmetric and receive identical updates.
Here, $E$ denotes the learned slot identity embeddings,
which distinguish the identically initialized slots
during joint encoding.

\paragraph{Routing weights.}
For each encoded chunk token $\bar x_{t,i}$, the learned router produces
a score $s_{t,in}$ for each slot $n$. These scores are normalized across
the $N$ slots using a softmax:
\begin{equation}
    R_{t,in}
    = \frac{\exp(s_{t,in})}
    {\sum_{n'=1}^{N}\exp(s_{t,in'})}.
\end{equation}
Thus, each token distributes its routing mass across the slots, with
$\sum_{n=1}^{N}R_{t,in}=1$.
For numerical stability, we add $\epsilon=10^{-6}$ to $r_{t,n}$
in the denominator of Eq.~(\ref{eq:routing}).

\paragraph{Fill level.}
The fill level accumulates the write strength $g_t$ of Eq.~(\ref{eq:gate}):
\begin{equation}
    u_t=u_{t-1}+(1-u_{t-1})\odot g_t .
    \label{eq:fill}
\end{equation}
Since $g_t\in[0,1]^N$, the fill level stays in $[0,1]$, grows when a slot is written, and never decreases.

\paragraph{Readout.}
% The readout is a cross-attention from $N_h$ learnable queries to the slots.
The readout is a cross-attention from $N_h=32$ learnable queries to the slots.
Let $a_{t,jn}$ be the standard attention logit between query $j$ and slot $n$.
Adding $\log u_{t,n}$ to this logit gives the attention weights
\begin{equation}
    \alpha_{t,jn}=\frac{u_{t,n}\exp(a_{t,jn})}{\sum_{n'}u_{t,n'}\exp(a_{t,jn'})},
    \label{eq:app_read}
\end{equation}
so a slot with zero fill level receives no weight.
In practice, $u$ is clipped at a small positive value before the logarithm.
% We use $N_h=32$ learnable read queries and therefore return
% 32 fixed-size history tokens at each policy query.

\paragraph{Fill regularizer.}
$\mathcal{L}_{\text{fill}}$ is defined in
Eq.~(\ref{eq:fill_loss}) and weighted by $\lambda_{\text{fill}}$
in Eq.~(\ref{eq:total_loss}).
It penalizes the current write strength in proportion to the
slot's previous fill level, discouraging repeated overwrites
and favoring less-filled slots.
The stop-gradient operator treats the previous fill level as
a fixed cost coefficient, preventing gradients through this
factor from modifying earlier fill updates.
This is a soft preference rather than a hard constraint:
filled slots can still be updated when doing so benefits
the action objective.

\paragraph{Cost.}
Each write processes $N+N_c$ tokens, and each readout attends to $N$ slots.
Both costs are constant over the episode.
In contrast, a key-value cache of all past frames grows linearly with time, and so does the cost of attending to it.

\section{Key-Moment Selection: Additional Details}
\label{app:keymoment}

Each predicted latent frame $\hat z_k$ is a grid of $P$ tokens in the latent space of the video encoder, and $\mu_k$ is the average over these tokens.
The world model keeps its original objective $\mathcal{L}_{\text{wm}}$ on all $F$ frames, with ground-truth future frames encoded into the same latent space as targets, and the action loss also back-propagates into its LoRA parameters through the selected latent $z^\star_t$ (Sec.~\ref{sec:action}).
% Before entering the policy, $z^\star_t$ is resampled to 64 tokens by learnable queries.
Before being passed to the policy, the selected latent frame is resampled from its original spatial tokens into 64 tokens using learnable queries.
% The candidate latents in Fig.~\ref{fig:selection_and_writes}b are decoded only for visualization; 
No latent is decoded during control.
The Gumbel temperature is parameterized as $\gamma=\exp(\rho)$,
where $\rho$ is a learnable scalar initialized to zero,
giving an initial temperature of $1.0$.
No predefined annealing schedule is used.
The scoring MLP uses one hidden layer of width 32 with a GELU
activation and outputs a scalar score for each candidate frame.
% To match the temporal spacing of the predicted latents,
$\mu_{-1}$ is the spatial-token average of the observed latent one temporal
step before the current observation.

\section{Policy and Training Details}
\label{app:training}

\paragraph{Action sampling.}
At test time, the action head integrates $v_\theta$ in
Eq.~(\ref{eq:flow}) from $\tau=0$ to $\tau=1$, starting from
Gaussian noise. We use four explicit Euler steps with a
uniform step size of $\Delta\tau=0.25$.

\paragraph{Training sequences.}
Each training sample includes a variable-length sequence of consecutive
20-frame history chunks from the same episode. Chunks are aligned to
the beginning of the episode, and only complete chunks preceding the
sampled policy query are used; any trailing incomplete chunk is excluded.
During training, memory is initialized independently for each sample
and reconstructed by processing these chunks chronologically with the
current parameters of the history-processing and memory modules.
This avoids reusing memory states computed with outdated parameters.
Gradients propagate across chunks without detaching the recurrent
memory state, allowing the action loss at the sampled query to
supervise earlier memory writes. During inference, model parameters
remain fixed, and memory is updated incrementally as new complete
history chunks become available, without reprocessing the entire
history at each policy query. The Cosmos VAE is frozen, while the
world model is fine-tuned with LoRA as described in
Sec.~\ref{sec:action}.

\paragraph{Hyperparameters.}
Table~\ref{tab:hparams} lists the main settings.
$F$ denotes the number of future latent frames, and $P$
denotes the number of spatial tokens per latent frame.
The base learning rate applies to trainable parameters
outside the action head.

\begin{table}[t]
    \centering
    \caption{Main hyperparameters of \method.}
    \label{tab:hparams}
    \small
    \setlength{\tabcolsep}{3pt}
    \renewcommand{\arraystretch}{1.08}
    \settowidth{\hparamvaluewidth}{$2880\;(40\times72)$}
    \begin{tabularx}{\columnwidth}{
        @{}l
        >{\raggedright\arraybackslash}X
        >{\centering\arraybackslash}p{\hparamvaluewidth}@{}
    }
        \toprule
        Part & Setting & Value \\
        \midrule
        Memory
        & number of slots $N$ & 32 \\
        & frames per history chunk & 20 \\
        & chunk tokens $N_c$ & 8 \\
        & history tokens $N_h$ & 32 \\
        \midrule
        World model
        & observed frames $T_o$ & 8 \\
        & future latent frames $F$ & 5 \\
        & spatial tokens per frame $P$ & $2880\;(40\times72)$ \\
        \midrule
        Key moment
        & Gumbel temperature $\gamma$
        & \shortstack[c]{learnable,\\initially $1.0$} \\
        \midrule
        Policy
        & action chunk length $K$ & 100 \\
        & executed commands per query & 40 \\
        & Euler integration steps & 4 \\
        \midrule
        Training
        & world-model loss weight $\lambda_{\text{wm}}$ & 0.05 \\
        & fill-loss weight $\lambda_{\text{fill}}$ & 0.01 \\
        & optimizer & AdamW \\
        & action-head learning rate & $1\times10^{-4}$ \\
        & base learning rate & $2.5\times10^{-5}$ \\
        & global batch size & 16 \\
        & training steps per task & 80,000 \\
        \bottomrule
    \end{tabularx}
\end{table}

\section{Asynchronous Execution Details}
\label{app:async}

\paragraph{Execution schedule.}
The asynchronous schedule in Sec.~3.5 uses separate
world-model and policy loops connected by a single-entry
key-latent buffer. Each entry stores the selected latent,
the identifier and timestamp of its source observation,
and its publication timestamp. A completed prediction
replaces the previous entry rather than joining a queue.
Policy queries begin after the first key latent becomes
available. Thereafter, each query combines the latest
available key latent with the current observation, robot
state, and history tokens, without waiting for a fresh
prediction. The same latent may serve multiple queries.
Its source observation must not be later than the current
policy observation.

The loops use separate CUDA streams, while access to the
shared VAE encoder is serialized. Consequently, avoiding
a wait for a new prediction does not eliminate contention
for shared GPU resources.

\paragraph{Timing protocol.}
For the comparison in Sec.~4.6, both schedules use the same
trained weights, sampling settings, and a single NVIDIA
RTX 5090. Observations are supplied at 30~Hz.
For each execution mode, we perform three repeated runs,
each with 30 warm-up policy queries followed by
200 timed policy queries.
The initial wait for the first key latent is excluded from
the reported statistics.

\paragraph{Real-world evaluation protocol.}
We additionally evaluate both execution modes on the physical robot. Each mode is evaluated in 12 physical rollouts for each of the five tasks, using the same initial object layouts and target-condition allocation. Both modes use identical trained weights and differ only in their execution schedules. SCS is computed following the protocol in Appendix~\ref{app:stage_scoring}.

\paragraph{Metric definitions.}
World-model latency spans the start of a prediction job
to publication of its selected key latent.
Action-policy latency spans policy-job start to completion,
including memory processing and shared-encoder waiting,
but excluding any wait for a new world-model prediction
before the policy job starts.
Blocking replanning latency spans publication of the
current observation to action-chunk output.
Key-latent age spans publication of the latent's source
observation to that same action-chunk output.
Thus, latent age includes prediction and subsequent reuse,
rather than measuring only time since latent publication.

\paragraph{Aggregation and results.}
Mean latencies are computed within each run and then averaged
across runs. Maximum latent age is the largest value across
all measured queries.
As reported in Table~\ref{tab:inference_efficiency},
asynchronous execution reduces mean blocking replanning latency from 1051.7 ms to 369.8 ms (64.8\%), while mean latent age increases from 1.05 s to 1.89 s. The maximum latent ages are 1.10 s and 2.25 s for synchronous and asynchronous execution, respectively.

In the physical evaluation, the unweighted average SCS across the five tasks is 83.8\% for synchronous execution and 82.1\% for asynchronous execution, corresponding to a difference of 1.7 percentage points. These results indicate that asynchronous execution achieves a similar level of task-completion performance under the evaluated conditions while substantially reducing blocking replanning latency.

\section{Experimental Setup and Evaluation Details}
\label{app:experiments}

\subsection{Real-World Platform and Training}
\label{app:experimental_setup}

\paragraph{Robot platform.}
Experiments are conducted on a Tien Kung humanoid
in a real-world tabletop setting.
At each policy query, the inputs comprise
$640\!\times\!480$ egocentric RGB images,
a natural-language instruction, and proprioception.
Images and robot trajectories are recorded at 30~Hz.
Across all tasks, the 32-dimensional proprioceptive state
contains seven joint positions per arm, six joint positions per hand,
and a six-dimensional pelvis pose.
The pelvis pose comprises three translational components
and three rotational components expressed as roll, pitch, and yaw.
Each 22-dimensional action contains seven joint commands per arm,
one command per hand, and a pelvis command in the same
six-dimensional representation.
The low-level controller executes these commands at the joint level.
Our action expert predicts 100 commands and executes the first 40 before replanning.

\paragraph{Demonstrations.}
We collect 619 demonstrations across five real-world
tasks through teleoperation.
Per-task demonstration counts are reported in
Table~\ref{tab:demonstration_counts}.
The demonstrations contain no stage, subtask, repetition,
relevant-history, or key-moment annotations.
All compared methods use the same task demonstrations
and preprocessing.

\begin{table}[t]
    \centering
    \caption{Real-world demonstration counts.}
    \label{tab:demonstration_counts}
    \small
    \begin{tabularx}{\columnwidth}{@{}Xr@{}}
        \toprule
        Task & Demonstrations \\
        \midrule
        Cook Rice & 100 \\
        Collect Switches & 99 \\
        Retrieve Switches in Order & 100 \\
        Pour Coffee & 120 \\
        Place Switch & 200 \\
        \midrule
        Total & 619 \\
        \bottomrule
    \end{tabularx}
\end{table}

\paragraph{Training configuration.}
We train one policy per task for 80,000 steps on
eight NVIDIA A100 GPUs.
The per-device batch size is two, giving a global
batch size of 16.
The training objective and optimization settings
are provided in Appendix~C and
Table~\ref{tab:hparams}.
Table~\ref{tab:real_world_configuration} summarizes
the model and data configuration.
No policy receives stage labels or subtask boundaries.
Ground-truth future frames provide world-model
supervision during training and are not supplied
as policy observations during inference.

\begin{table}[t]
    \centering
    \caption{
        Training and inference configuration of
        \method{} on the real-world tasks.
    }
    \label{tab:real_world_configuration}
    \small
    \setlength{\tabcolsep}{3pt}
    \renewcommand{\arraystretch}{1.08}
    \begin{tabularx}{\columnwidth}{
        @{}
        >{\raggedright\arraybackslash}X
        >{\raggedleft\arraybackslash}X
        @{}
    }
        \toprule
        Setting & Value \\
        \midrule
        World model & Cosmos-Predict2-2B-Video2World \\
        History features & Frozen DINOv2 \\
        Frames per history chunk & 20 \\
        Memory slots & 32 \\
        History tokens & 32 \\
        Resampled key-latent tokens & 64 \\
        Training steps per task & 80,000 \\
        Training hardware & $8\times$ NVIDIA A100 \\
        Global batch size & 16 \\
        State/action dimensions & 32/22 \\
        Predicted/executed commands & 100/40 \\
        Recording frequency & 30~Hz \\
        \bottomrule
    \end{tabularx}
\end{table}

\subsection{Baseline Training and Adaptation}
\label{app:baseline_implementation}

We fine-tune the four baselines introduced in Sec.~4.1
on the same task demonstrations.
Evaluation follows the protocol in
Appendix~\ref{app:stage_scoring}.

\paragraph{MemoryVLA.}
We initialize from the OpenVLA-7B checkpoint and
fine-tune the vision and language backbones together
with the memory and action modules.
The learning rate is $2\times10^{-5}$, the global batch
size is 64, and the training budget is 60,000 steps.
The memory length is set to 16.

\paragraph{GR00T N1.7.}
We initialize from GR00T-N1.7-3B and register the robot
through an embodiment-specific modality configuration.
The vision and language backbones are frozen, while
the multimodal projector and diffusion action head
are fine-tuned.
The learning rate is $10^{-4}$, the global batch size
is 32, and the training budget is 50,000 steps.

\paragraph{Fast-WAM.}
All tasks use 32-dimensional proprioceptive states and
22-dimensional actions.
Training uses eight GPUs with a per-device batch size
of two and a budget of 500,000 steps.

\paragraph{$\Psi_0$.}
We initialize from a pretrained $\Psi_0$ checkpoint
and fine-tune the action expert while keeping the
vision-language backbone frozen.
The learning rate is $10^{-4}$ with a cosine schedule
and 1,000 warm-up steps.
The batch size is eight, and the training budget is
60,000 steps.

\subsection{Task Design and Stage Definitions}
\label{app:task_procedures}

\paragraph{Out-of-view cue tasks.}
These tasks use visual pointing cues to specify the
destination of a pouring or placement operation.
The cue is absent during subsequent transport to
the indicated destination.

\begin{description}
    \item[Pour Coffee (5 or 7 stages).]
    To evaluate the policy's ability to select targets based on earlier
    pointing cues and perform consecutive operations, each rollout
    comprises multiple pouring cycles under the same evaluation protocol.
    Of the 12 rollouts, six require two pours and six require three pours.
    Before each pour, a human points to a randomly selected cup among
    the three candidates and withdraws the cue before the robot lifts
    the coffee bottle.

    A \emph{grasp-and-lift} stage requires a stable
    lift of the bottle.
    A \emph{pour-and-return} stage requires moving
    the bottle to the currently indicated cup,
    completing the pour, restoring the bottle upright,
    and placing it back on the table with the grasp
    released.

    \textbf{Two pours (5 stages):}
    \textbf{P1,} grasp and lift;
    \textbf{P2,} first pour and return;
    \textbf{P3,} grasp and lift again;
    \textbf{P4,} second pour and return;
    \textbf{P5,} return to the predefined ready posture and stop.

    \textbf{Three pours (7 stages):}
    \textbf{P1,} grasp and lift;
    \textbf{P2,} first pour and return;
    \textbf{P3,} grasp and lift again;
    \textbf{P4,} second pour and return;
    \textbf{P5,} grasp and lift again;
    \textbf{P6,} third pour and return;
    \textbf{P7,} return to the predefined ready posture and stop.

    \item[Place Switch (4 or 5 stages).]
    A human initially points to either the red
    container on the robot's left or the gray
    container on its right.
    The cue is withdrawn before the robot transports
    the switch to the indicated container.

    Both target conditions share the first two stages.
    \textbf{S1, grasp the switch:}
    the robot turns toward the right-side source location, bends forward, and lowers its body to establish a stable grasp of the switch.
    \textbf{S2, lift and stand upright:}
    the robot lifts the switch clear of its support
    and returns to an upright posture while
    maintaining the grasp.

    For the left red container, three further stages
    are scored.
    \textbf{S3, turn toward the target:}
    the robot rotates its torso toward the red
    container while holding the switch.
    \textbf{S4, position above the container:}
    the robot transports the held switch to a
    placement configuration above the red container.
    \textbf{S5, release:}
    the robot releases the switch so that it remains
    inside the red container.

    For the right gray container, two further stages
    are scored.
    \textbf{S3, position above the container:}
    the robot transports the held switch to a
    placement configuration above the gray container.
    \textbf{S4, release:}
    the robot releases the switch so that it remains
    inside the gray container.

    A correct target decision followed by execution
    failure receives half credit for the affected
    stage; selecting the wrong target or continuation
    receives zero.
\end{description}

\paragraph{Aliased-stage tasks.}
These tasks revisit similar RGB observations and robot
states at different points in the rollout, while the correct
continuation depends on the preceding task history.

\begin{description}
    \item[Cook Rice (5 stages).]
    \textbf{R1, open the lid:} the robot opens the rice-cooker
    lid at position~1. Full credit requires the lid to reach
    and remain in the open configuration required for scooping.
    \textbf{R2, first scoop:} the robot picks up the cup,
    scoops rice, pours it into the cooker, puts the cup down,
    and returns to the scoop-ready configuration.
    \textbf{R3, second scoop:} it repeats the
    scoop--pour--return cycle once.
    \textbf{R4, close the lid:} after exactly two scoops,
    the robot fully closes the lid.
    \textbf{R5, start cooking:} after returning to its ready
    posture, the robot activates the cooking switch and
    changes it to the cooking state.
     The initial state $a_1$ and the post-closure state $a_8$ have similar observations but require opening the lid and pressing the start button, respectively. The $a_3$ and $a_6$ observations are also similar, while their subsequent continuations differ according to completed progress.

    \item[Collect Switches (2 stages).]
    \textbf{C1, collect switch 1:} the robot retrieves the
    right-side switch and places it in the front-right
    container.
    \textbf{C2, collect switch 2:} it retrieves the left-side
    switch and places it in the left container.
    Both stages begin from similar camera observations
    and robot configurations, and switch~1 is initially
    outside the common forward view. Selecting the correct switch and destination but failing to complete the grasp or placement receives half credit; selecting the previously collected switch or the wrong container receives zero.

    \item[Retrieve Switches in Order (3 stages).]
    \textbf{O1--O3} require retrieving the first, second,
    and third switch in the predefined order and placing
    each one in the front collection bin.
    After each placement, the removed switch is replenished,
    and the robot returns to a similar initial configuration,
    so three similar switches are again visible at the
    beginning of the next stage.
    For each stage, selecting the correct switch but failing to complete the grasp, transport, or placement receives half credit; selecting a switch at a different order position receives zero.
    % Stopping after O3 is required for strict task success
    % but is not scored as an additional stage.
    % Beginning a fourth retrieval makes the rollout a strict
    % failure without changing the previously assigned
    % O1--O3 stage scores.
    Stopping after O3 is not scored as
    an additional stage, and beginning a fourth retrieval does not change the
    O1--O3 stage scores.

    All three retrievals are illustrated in
    Fig.~\ref{fig:real_world_tasks}; the common pre-grasp
    observation is shown once.
\end{description}

\begin{figure*}[t]
    \centering
    \includegraphics[width=0.9\textwidth]{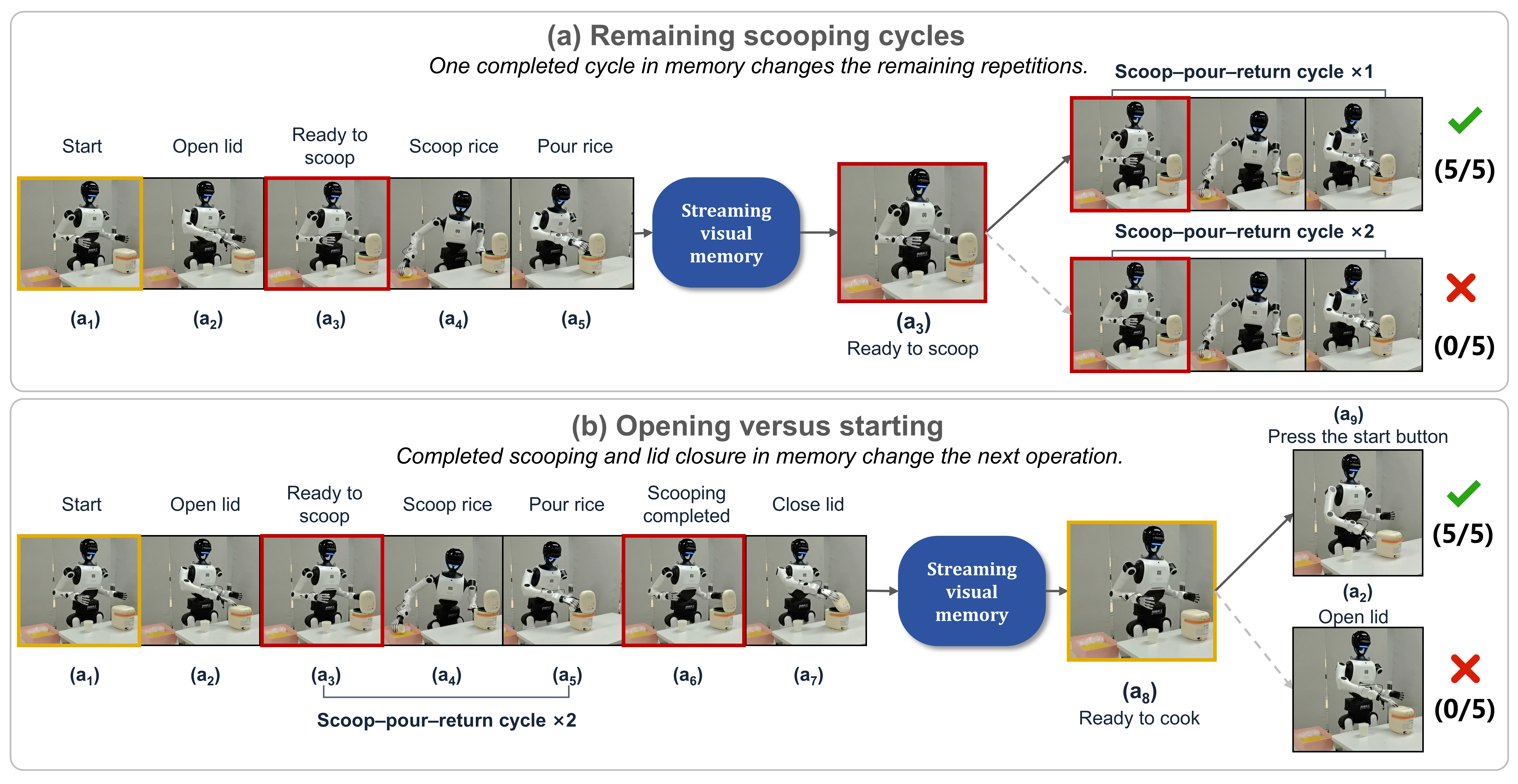}
    \caption{
        \textbf{History-conditioned behavior on Cook Rice.}
        Each row illustrates a test under a specified memory
        condition, with the current observation and two possible
        continuations.
        Green check marks denote correct, history-consistent
        continuations (5/5), while red crosses denote
        incorrect actions (0/5).
    }
    \label{fig:memory_intervention}
\end{figure*}

\subsection{Stage-Based Scoring}
\label{app:stage_scoring}

\paragraph{Evaluation protocol.}
Each method undergoes 12 physical rollouts per task from the
same initial object layouts, following Appendix~\ref{app:task_procedures}.
Before each pour, a target cup is randomly selected, with balanced
counts across the three cups over all prescribed pours.
Each Place Switch target is assigned six rollouts.
Rollouts end at the prescribed terminal condition, an unrecoverable
failure, or an operator's safety stop.

\paragraph{Stage scores.}
Each stage receives zero for an incorrect or absent
decision, $0.5$ for a correct decision followed by
execution failure, and one for successful physical
completion. The decision concerns the selected object,
target, or continuation, while physical completion
follows the task-specific criteria in
Appendix~\ref{app:task_procedures}.

\paragraph{Failure handling.}
Unreachable stages receive zero.
In Cook Rice only, if R1 fails, it receives zero and an operator opens the lid to the predefined R2 entry configuration.
R2--R5 are scored from subsequent autonomous execution.
No other corrective intervention is used.
% History-intervention trials are excluded from the main scores.

\paragraph{Aggregation.}
For rollout $r$ of task $\tau$, let $K_{r,\tau}$ denote
the number of stages prescribed by its test condition,
and let $s_{r,\tau,k}\in\{0,0.5,1\}$ be the score
of stage $k$.
The prescribed stage count remains unchanged if
the rollout terminates early.
The Stage-Completion Score is
\begin{equation}
    \mathrm{SCS}_{r,\tau}
    = \frac{100}{K_{r,\tau}}
      \sum_{k=1}^{K_{r,\tau}} s_{r,\tau,k}.
    \label{eq:stage_completion_score}
\end{equation}
Task SCS is the mean over its 12 rollouts, with
each rollout receiving equal weight.
``Cue Avg.'' averages Pour Coffee and Place Switch;
``Stage Avg.'' averages Cook Rice, Collect Switches,
and Retrieve Switches in Order.
``All Avg.'' is the unweighted mean over all five tasks.

\subsection{Component Ablations}
\label{app:component_ablations}

The full model and four variants are independently retrained
on Cook Rice using the same demonstrations and number of
training steps. Each is evaluated in 12 physical rollouts
under matched conditions, following the SCS rubric in
Appendix~\ref{app:stage_scoring}.

\paragraph{Variant definitions.}
\textbf{w/o Memory} and \textbf{w/o Key Latent} remove
the history-memory and future-latent branches and their
output tokens, respectively; \textbf{w/o Both} removes both.
Removed tokens are omitted rather than replaced with zero
or learnable placeholders. The remaining branches and
action-head architecture are unchanged.
\textbf{Final Latent} retains memory but replaces learned
temporal selection with the last predicted latent frame.
All spatial tokens of that frame undergo the same projection
and token-resampling procedure as the selected latent.

\begin{table*}[t]
    \centering
    \caption{
        History-conditioned continuation tests on Cook Rice.
        The last two columns report the proportions of trials
        in which the robot performs incorrect actions or completes the correct, history-consistent continuation.
        Each test comprises five physical trials.
    }
    \label{tab:history_intervention}
    \small
    \setlength{\tabcolsep}{4pt}
    \renewcommand{\arraystretch}{1.1}
    \begin{tabularx}{\textwidth}{@{}XXXcc@{}}
        \toprule
        Current state &
        History used to reconstruct memory &
        History-consistent continuation &
        \shortstack{Incorrect actions} &
        \shortstack{Correct actions} \\
        \midrule
        Scoop-ready state $a_3$ &
        Lid opening followed by exactly one complete
        scoop--pour--return cycle &
        Exactly one additional cycle, followed by lid closure &
        0/5 &
        5/5 \\
        \addlinespace
        Post-closure state $a_8$ &
        Lid opening, two complete scoop--pour--return cycles,
        and lid closure &
        Press the start button rather than reopen the lid &
        0/5 &
        5/5 \\
        \bottomrule
    \end{tabularx}
\end{table*}

\section{History Intervention on Cook Rice}
\label{app:memory_intervention}

As shown in Fig.~\ref{fig:real_world_tasks}(a),
Cook Rice revisits similar visual observations and
proprioceptive states at different task stages,
while the correct continuation depends on prior progress.
Here, we provide details of the two memory interventions
introduced in Sec.~\ref{sec:history_conditioned_behavior}.

\paragraph{Intervention protocol.}
For each test, we provide a specified memory condition
and examine the robot's subsequent behavior, as shown
in Fig.~\ref{fig:memory_intervention}.
The figure illustrates the intervention setup for each test under a specified memory condition, contrasting the history-consistent
continuation with an incorrect alternative.
At the designated test state, we replace the robot's
memory with that reconstructed from the specified
recorded history, while retaining the other policy
inputs obtained at that state.
During subsequent physical execution, memory continues
to update with new observations.

\paragraph{Remaining scooping cycles.}
The first intervention takes place at the scoop-ready
state $a_3$, with memory reconstructed from the history
up to the return to $a_3$ after one completed
$a_3$--$a_5$ cycle.
Memory is reconstructed by replaying a recorded sequence
of lid opening followed by exactly one complete
scoop--pour--return cycle.
The correct continuation is to complete exactly one
additional cycle and then close the lid,
rather than perform two additional cycles.

\paragraph{Opening versus starting.}
The second intervention takes place at the post-closure
state $a_8$, whose RGB observation and proprioceptive
state are similar to those of the initial state $a_1$.
Memory is reconstructed by replaying recorded images
of lid opening, two completed scoop--pour--return
cycles, and lid closure.
The correct continuation is to proceed to $a_9$
and press the start button, rather than return
to $a_2$ to reopen the lid.

\paragraph{Evaluation and results.}
Each intervention is evaluated in five physical trials.
A trial is successful only if the robot physically
completes the specified history-consistent continuation.
Incorrect or absent decisions count as failures.
The robot completes the history-consistent continuation
(green check marks) in all five trials of each test,
with no instances of the illustrated incorrect alternative
(red crosses; Fig.~\ref{fig:memory_intervention};
Table~\ref{tab:history_intervention}).

\end{document}